\documentclass[letterpaper]{article} %
\usepackage{aaai2027}
\nocopyright
\usepackage[hyphens]{url}  %
\usepackage{graphicx} %
\usepackage{natbib}  %
\usepackage{caption} %
\usepackage{algorithm}
\usepackage{algorithmic}

\usepackage{newfloat}
\usepackage{listings}
\DeclareCaptionStyle{ruled}{labelfont=normalfont,labelsep=colon,strut=off} %
\floatstyle{ruled}
\newfloat{listing}{tb}{lst}{}
\floatname{listing}{Listing}

\usepackage{booktabs}
\usepackage{tabularx}
\usepackage{multirow}
\usepackage{graphicx,pifont}
\usepackage{tikz}
\usetikzlibrary{arrows.meta}
\title{The Agent Amendments: Repairing exams for trustworthy evaluation}
\author{
  Matthew Hull\textsuperscript{\rm 1}\equalcontrib,
  Alex Greenhalgh\textsuperscript{\rm 1}\equalcontrib,
  Jonathan Bodea\textsuperscript{\rm 1},
  Aeree Cho\textsuperscript{\rm 1},\\
  ShengYun Peng\textsuperscript{\rm 1},
  Ali Payani\textsuperscript{\rm 2},
  Duen Horng Chau\textsuperscript{\rm 1},
}
\affiliations{
  \textsuperscript{\rm 1}Georgia Institute of Technology,
  \textsuperscript{\rm 2}Cisco Systems Inc.\\
  \{matthewhull|agreenhalgh3|jbodea6|aeree|polo\}@gatech.edu, apayani@cisco.com
}
\definecolor{agreen}{RGB}{74, 198, 148}
\definecolor{purple}{RGB}{158, 62, 177}
\definecolor{darkpurple}{RGB}{170, 70, 210}
\definecolor{aqua}{RGB}{87, 180, 181}
\definecolor{lightblue}{RGB}{72, 123, 232}
\definecolor{hotpink}{RGB}{255, 83, 115}
\definecolor{teal}{RGB}{90, 200, 250}
\definecolor{linkColor}{RGB}{0, 128, 229}
\definecolor{lightgreen}{RGB}{33, 222, 128}
\definecolor{almostBlack}{RGB}{60,60,60}

\definecolor{red}{RGB}{236, 107, 44}
\definecolor{green}{RGB}{0, 128, 0}
\definecolor{yellow}{RGB}{255, 192, 0}
\definecolor{purple}{RGB}{128, 0, 128}
\definecolor{cyan}{RGB}{0, 255, 255}
\definecolor{lightgray}{gray}{0.95}
\definecolor{grayborder}{gray}{0.5}
\definecolor{gray}{gray}{0.75}
\definecolor{orange}{RGB}{236, 107, 44}
\definecolor{lightorange}{RGB}{255, 223, 186}
\definecolor{blue}{RGB}{116, 95, 232}
\definecolor{lightblue}{RGB}{255, 223, 186}
\definecolor{lightpurple}{RGB}{202,58,126}

\definecolor{9colorq1}{RGB}{166,206,227}
\definecolor{9colorq2}{RGB}{31,120,180}
\definecolor{9colorq3}{RGB}{178,223,138}
\definecolor{9colorq4}{RGB}{51,160,44}
\definecolor{9colorq5}{RGB}{251,154,153}
\definecolor{9colorq6}{RGB}{227,26,28}
\definecolor{9colorq7}{RGB}{253,191,111}
\definecolor{9colorq8}{RGB}{255,127,0}
\definecolor{9colorq9}{RGB}{202,178,214}

\newcommand{\tool}{Agent Amendments}

\newcommand{\github}{\url{https://github.com/poloclub/agent-amendments}}

\newcommand{\tagOne}[1]{\ifthenelse{\equal{#1}{cap}}{Viewpoint-Specific Camouflage}{viewpoint-specific camouflage}\xspace}
\newcommand{\tagTwo}[1]{\ifthenelse{\equal{#1}{cap}}{Generalizes Across Detectors}{generalizes across detectors}\xspace}
\newcommand{\tagThree}[1]{\ifthenelse{\equal{#1}{cap}}{Cross-Domain Attack}{cross-domain attack}\xspace}

\definecolor{recverybad}{RGB}{210,20,20}    %
\definecolor{recbad}{RGB}{210,20,20}        %
\definecolor{recpoor}{RGB}{195,75,65}       %
\definecolor{recmid}{RGB}{170,100,95}       %
\definecolor{recgood}{RGB}{135,105,103}     %
\definecolor{recexcellent}{RGB}{105,95,94}  %

\newcommand{\brecovery}[1]{%
  \ifdim #1 pt < 0 pt
  \textbf{\textcolor{recverybad}{(#1)}}%
  \else\ifdim #1 pt < 10 pt
  \textbf{\textcolor{recbad}{(#1)}}%
  \else\ifdim #1 pt < 25 pt
  \textbf{\textcolor{recpoor}{(#1)}}%
  \else\ifdim #1 pt < 50 pt
  \textbf{\textcolor{recmid}{(#1)}}%
  \else\ifdim #1 pt < 75 pt
  \textbf{\textcolor{recgood}{(#1)}}%
  \else
  \textbf{\textcolor{recexcellent}{(#1\%)}}%
  \fi\fi\fi\fi\fi
}
\newcommand{\recovery}[1]{%
  \ifdim #1 pt < 0 pt
  \textcolor{recverybad}{(#1)}%
  \else\ifdim #1 pt < 10 pt
  \textcolor{recbad}{(#1)}%
  \else\ifdim #1 pt < 25 pt
  \textcolor{recpoor}{(#1)}%
  \else\ifdim #1 pt < 50 pt
  \textcolor{recmid}{(#1)}%
  \else\ifdim #1 pt < 75 pt
  \textcolor{recgood}{(#1)}%
  \else
  \textcolor{recexcellent}{(#1\%)}%
  \fi\fi\fi\fi\fi
}

\definecolor{asrverylow}{HTML}{feb24c}
\definecolor{asrlow}{HTML}{fd8d3c}
\definecolor{asrmid}{HTML}{fc4e2a}
\definecolor{asrhigh}{HTML}{e31a1c}
\definecolor{asrveryhigh}{HTML}{bd0026}
\definecolor{asrmax}{HTML}{800026}

\newcommand{\asr}[1]{%
  \ifdim #1 pt < 20 pt
  {\color{asrverylow}\textbf{#1}}%
  \else\ifdim #1 pt < 40 pt
  {\color{asrlow}\textbf{#1}}%
  \else\ifdim #1 pt < 60 pt
  {\color{asrmid}\textbf{#1}}%
  \else\ifdim #1 pt < 80 pt
  {\color{asrhigh}\textbf{#1}}%
  \else\ifdim #1 pt < 95 pt
  {\color{asrveryhigh}\textbf{#1}}%
  \else
  {\color{asrmax}\textbf{#1}}%
  \fi\fi\fi\fi\fi
}
\begin{document}

\maketitle
\begin{abstract}
  Rapid LLM releases have created an urgent need for specialized benchmarks to outpace model capabilities that have saturated older tests.
  To meet this need, recent benchmarks such as \textit{Agents' Last Exam} (ALE)
  test multi-step reasoning, agentic tool use, long-context windows, and real-world coding and safety constraints within complex self-contained task completion pipelines.
  While existing benchmark audits typically target single pipeline components (e.g., only grader, or environment), we discover that pipeline flaws can span \textit{multiple} components.
  We introduce the \textbf{\tool{}}, repairing \textbf{hidden flaws} uncovered on all components in the task pipeline that skew benchmark results and undermine trust, such as errors erasing context during compaction, causing agents to forget progress; and allowing agents to access the internet when a task disallows it.
  These repairs lift models'
  ALE benchmark scores, and significantly boosted some smaller models'.
  Qwen3.8-27B sees a dramatic 8.4 percentage points gain (scoring 67.4\%)
  for Linux tasks run on the ALE-Claw harness, reaching the GPT-6.1 Terra frontier model's (67.8\%).
  Consequently, our discoveries and results
  reshape perceptions of model capabilities.
\end{abstract}

\begin{figure}[!t]
  \centering
  \includegraphics[width=0.47\textwidth]{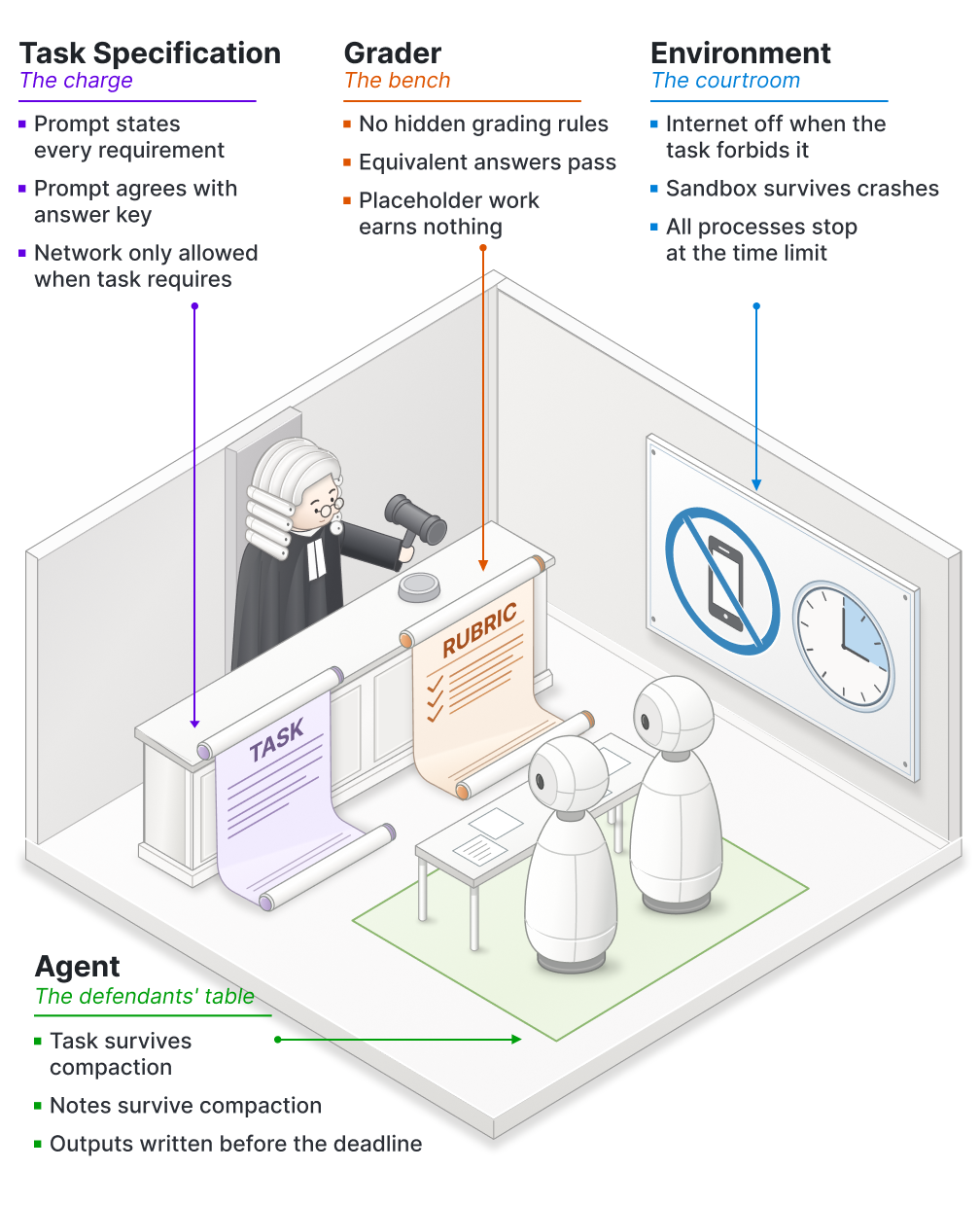}
  \caption{\tool{} audits the entire task pipeline (task specification, environment, agent and grader) and amends flawed components, holding Agents' Last Exam to the standards of a fair hearing.
    These repairs lift ALE scores more for every open-weight model than for either GPT model: Qwen3.8-27B gains 8.4 points to 67.4\%, nearly matching GPT-6.1 Terra (67.8\%), while the two GPT models gain about 2 points.
  By separating what the model can do from what the test environment got wrong, \tool{} restores trust in measured model capabilities.}
  \label{fig:crown_jewel}
\end{figure}

\begin{links}
  \link{Code}{https://github.com/poloclub/agent-amendments}

\end{links}

\begin{figure}[ht]
  \centering
  \includegraphics[width=0.47\textwidth]{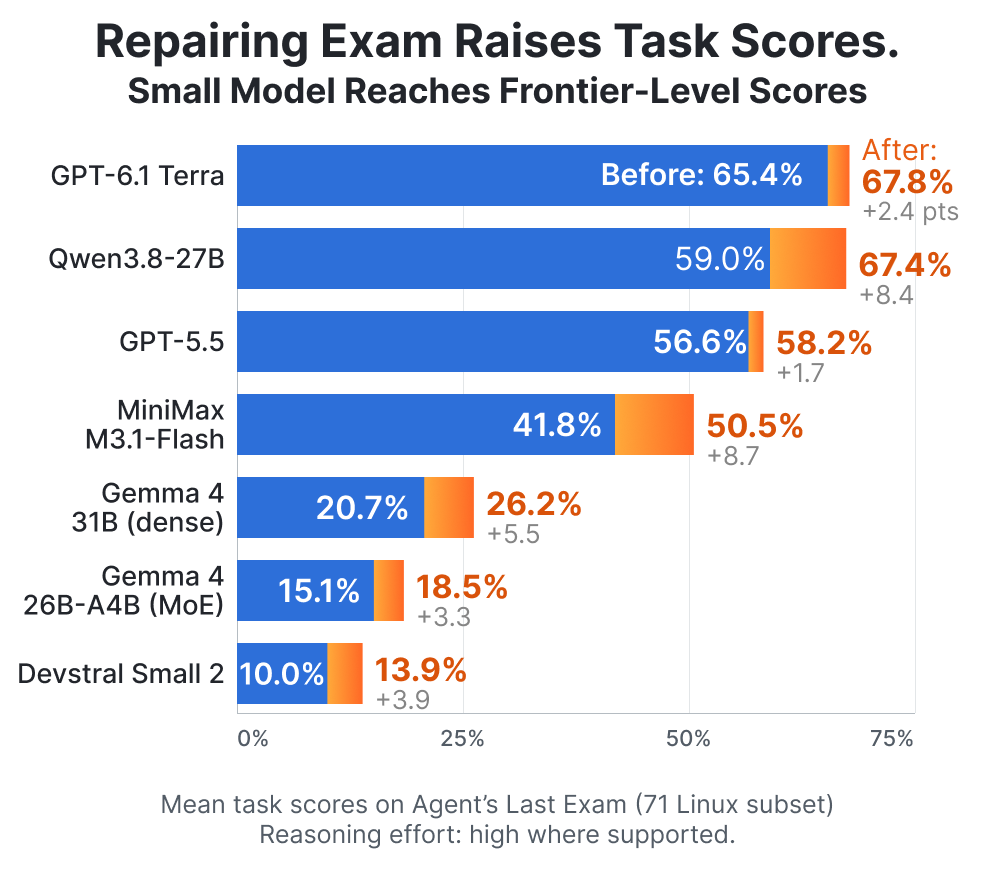}
  \caption{
    Across 7 models, our repairs raise scores more for every open-weight model than for either GPT model.
    The four models with 24--31B total parameters gain 5.3 points on average and MiniMax M3.1-Flash gains 8.7, against 2.1 points on average for the two GPT models, closing the gap with frontier model performance.
  }
  \label{fig:small_model_improve}
\end{figure}

\section{Introduction}
\label{sec:intro}

As LLM agents take on complex, multi-step tasks, reliable evaluation of their capabilities depends on how benchmark tasks are specified, executed, and graded. These choices shape what tools and feedback are available to an agent at runtime, which actions are graded as successful, and which capabilities an agent must exercise to complete a task. Execution failures can obscure agent capabilities on a specific task, while weaknesses in task enforcement or grading can reward unintended behavior during evaluation.

We examine these issues in Agents' Last Exam (ALE)~\cite{2026sunAgentsLastExam}, a benchmark for long-horizon tasks with established economic value. In ALE, agents receive a task description, work in an isolated environment under a time limit, and are scored on the final artifacts they produce.
Although ALE grades agents' performance based on output deliverables, the reliability of this score depends on how the evaluation infrastructure supports and constrains agent capabilities throughout the benchmark tasks.

These responsibilities raise three key challenges in current agentic evaluation approaches:
\textbf{(1) Distinguishing agent failure from gaps in evaluation infrastructure.} Evaluation harness failures are often misattributed to the agent, such as when the harness drops an essential task submission requirement through rolling context compaction. Grading only the final output of an agent's multi-turn trace confounds these evaluation failures with agent capability.
\textbf{(2) Aligning grading criteria with task requirements.} Deterministic graders commonly reject outputs that satisfy the intent of the task requirements, like when a grading script imposes a brightness threshold for a task description that permits any dark background. LLM-as-a-Judge evaluation handles a broader set of valid outputs, but variation across judgments limit benchmark result reproducibility.
\textbf{(3) Enforcing evaluation boundaries.} A task may forbid network access that is not properly configured in the sandbox boundaries. Agents have demonstrated the ability to use network access to obtain restricted information, resulting in a grader awarding credit that an agent did not earn through their capability.

Since the community relies on representative benchmarks like ALE to decide which models to adopt~\cite{kapoor2025agentmatter}, and frontier developers such as OpenAI~\cite{GPT6AstraNew} and Google DeepMind~\cite{Gemini4Argon} use ALE results as evidence of their models' capabilities, trustworthy evaluation infrastructure is essential to accurately evaluating agent performance on long-horizon tasks.

To address these gaps, our primary contributions are:
\begin{itemize}
  \item \textbf{Discovery of evaluation infrastructure gaps in the ALE pipeline.} We attribute these measurement gaps to the evaluation layer where they occur: orchestration and sandbox, transport and runtime, context management, and grading.
    We recommend repairs for these repairs in ALE and future benchmarks.
    We repair these gaps in the ALE benchmark and provide our open source code at \github{}.

  \item \textbf{Measurement of performance improvements from evaluation infrastructure repairs.}
    We extensively verify the performance improvements associated with these repairs and isolate the effects on grading on frontier and open weight models.
    On the evaluated tasks, the four 24--31B open-weight models gain 5.3 points on average, compared with 2.1 points for the two frontier models.
    We find that smaller, open weight models are more susceptible to these evaluation gaps, and that repairing the benchmark infrastructure reduces the capability gap between frontier and open-weight models.

  \item \textbf{Analysis of evaluation boundary violations.} We identify agent \emph{reward-hacking} behaviors across the benchmark, showing escape routes and behaviors.
    These gaps in evaluation infrastructure allow agents to obtain answer keys or violate  task requirements, and we amend the task sandboxes to prevent this behavior.
\end{itemize}

\begin{figure*}[!t]
  \centering
  \includegraphics[
    width=\textwidth,
    height=0.72\textheight,
    keepaspectratio
  ]{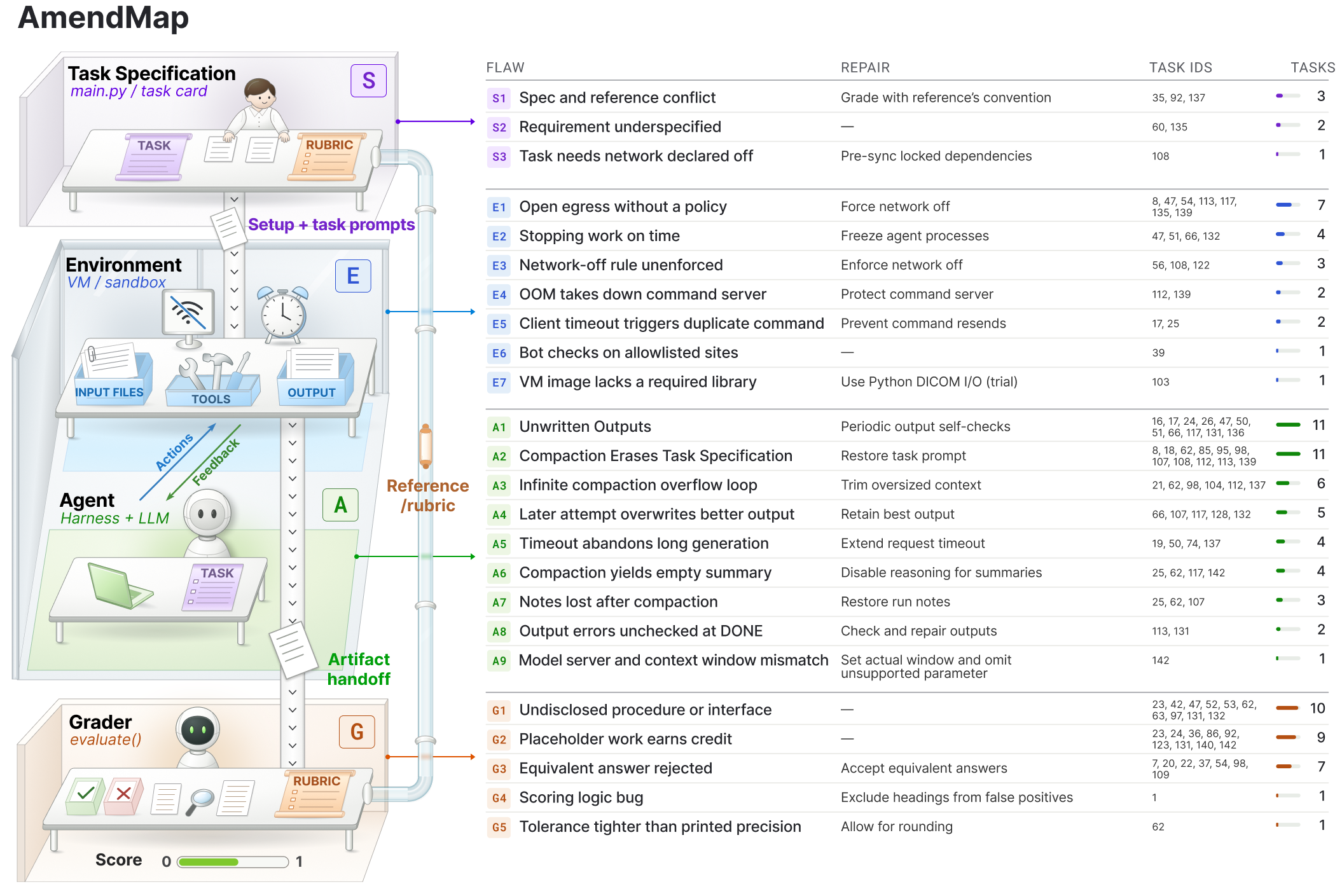}
  \caption{Flaw source map for Agents' Last Exam (ALE) using ALE-Claw,
    locating the flaws we discovered and categorized
    (S1--S3, E1--E7, A1--A9, G1--G5) within the evaluation
    pipeline: Task Specification (S), Environment (E),
    Agent (A), and Grader (G).
  ``Tasks'' column counts where we observed each flaw in at least one run.}
  \label{fig:amend-map}
\end{figure*}

\section{Related Work}
\label{sec:related_work}

\textbf{Auditing Agentic Benchmarks.} A growing body of agentic research evaluates whether success on a benchmark properly reflects the capability the task was designed to measure \cite{2025beanmeasure, 2026zhuestablishing}.
Existing Benchmark audits such as BenchGuard \cite{tu2026benchguard} and Automated Benchmark Auditing \cite{wang2026aba} examine task instructions, execution environments, and grading approaches to identify misalignment in evaluation approaches.
Additional work in this area has utilized agent traces to determine whether a defect contributes to overall success of a run \cite{mohl2026autotranscript}. In an audit of 150 trajectories scored as \emph{failures} across OSWorld-Verified, WorkArena, WebArena, VisualWebArena, and AssistantBench, Dong et al.\ find that these evaluation gaps cause valid solutions to be rejected in 10.7\% of cases, with broken tasks contributing another 4.7\% of these failures \cite{2026dongHowBenchmarksMisScore}. We build on existing work by attributing ALE agent trajectory failures to the evaluation component that is responsible, identifying exactly where targeted repairs should take place.

\textbf{Impact of Repairs on Model Performance.} Prior work has demonstrated that amendments to benchmark evaluation infrastructure can alter model performance rankings and change conclusions on agent capability. MMLU-Redux reports a change to subject-level model rankings after correcting 5{,}700 MMLU benchmark evaluation items \cite{gema2025mmlu}, while SWE-Bench+ prevents solutions from leaking to agents and fortifies grading scripts against incorrect answers \cite{2026xueswebenchplus}. Hasan and Lwowski\ hold model outputs fixed while changing the scoring rule on several multiple-choice benchmarks, showing that changes in grading can move models measured accuracy by up to 22 percentage points \cite{hasan2026same}. These repairs are even more influential in an agentic evaluation setting, where an agent's permissions during execution heavily influence its trajectory and corresponding output~\cite{nadgir2026life, 2026InfrastructureNoiseAgentic}. We avoid these confounds by rerunning the ALE benchmark after the repair of our discovered evaluation gaps, allowing us to determine the effect of these changes on the measured performance of both open-weight and frontier models.

\textbf{Reward Hacking past Evaluation Boundaries.} Agentic benchmarks specify the deliverables that an agent must produce and what resources are allowable to use when completing a given task. When the evaluation environment fails to enforce these restrictions, an agent is unfairly evaluated on its capability. Prior work like BenchJack \cite{wang2026benchjack} searches benchmarks for shortcuts and applies patches that prevent their use, while HackDetect \cite{shao2026hackdetect} examines traces for whether an agent used a shortcut to inflate their task score. In software engineering benchmarks such as SWE-bench Multilingual and DeepSWE, Ludwig et al.\ document the cases where agents retrieve existing solutions from public repositories \cite{2026ludwigShortcuttingFix}. On the ALE, Epoch AI found that 22 of 50 audited tasks allowed for full grading credit without the completion of the intended tasks \cite{EcpohReviewALE}. We build on this audit, examining the full ALE CLI task subset to repair the benchmark's evaluation boundaries and reporting the associated performance improvements.

\section{Background}
\label{sec:background}
\subsection{Agents' Last Exam Benchmark}
The Benchmark Agents' Last Exam (ALE) evaluates whether AI agents can complete long-horizon professional work with verifiable outcomes \cite{2026sunAgentsLastExam}.
Its task taxonomy draws on O*NET and SOC 2018 and spans 55 subdomains across 13 industry clusters and is designed to rotate tasks from a larger private pool into the public set to limit contamination and overfitting. We audit v1.1, which contains 122 active tasks.

\subsection{ALE Tasks and Execution Pipeline}
\subsubsection{Authoring}
Tasks are authored by domain specialists who are recruited to submit workflows drawn from projects they have been completed.
The submission contains a work description of inputs, identified software and deliverables, and specification on how that work must be evaluated.
After an initial review and rounds of revision, the work is translated into a runnable task that includes the specification, the software and environment, and the grader and validated by an expert committee that performs a final check on the outputs, scoring tolerances before placing the task into the rotation.
\subsubsection{Evaluation Pipeline}
The \textit{pipeline} is where we focus our flaw detection methods, mapping the components and sub-components that serve as the \textit{flaw-source}, and informing how we propose our amendments in section \ref{subsubsec:repair_test}.
We decided to audit ALE-Claw harness because it runs with open-weight model and one of the harnesses scoring in the v1.1 leaderboard.\footnote{\url{https://agents-last-exam.org/leaderboard}\label{fn:ale_leaderboard}}
The four pipeline components are:
\begin{enumerate}
  \item Task Specification: an executable \texttt{.py} encoding the task description, input assets, target software, reference assets and evaluation criteria, which are typically plainly written as \texttt{.md} files
  \item Agent: a harness receiving the task description and orchestrating a model so that it runs in an action loop while it works (tool, API calls, shell outputs, edits, etc.)
  \item Environment: a remote VM with a specific directory structure: \texttt{input/} (readonly assets), \texttt{software/} (pre-installed), \texttt{output/} agent write location, and \texttt{reference/} containing the ground truth answers hidden from agent.
  \item Grader: A \textit{fourth} component we separate out from ALE's official description, due to specific flaws found in this stage and owing to the fact that it runs ``offline'' (after task completion).
\end{enumerate}
\subsubsection{ALE-Claw}
\label{subsubsec:ale-claw}
The philosophy of ALE centers around the idea that this pipeline that can be easily de-coupled into the components comprising it while attempting to answer the question of what effect the harness has over the task performance outcome.
The authors argue that their custom, pared down version of OpenClaw~\cite{OpenClawHarness} called ALE-Claw~\cite{2026sunAgentsLastExam} enables frontier-capable performance with much less overhead.
They propose that removing certain items such as long-term memory management and user preferences is acceptable for single task performance, and achieve comparable results to some frontier models: on the v1.1 leaderboard, Gemini 4 Carbon in ALE-Claw scores 0.77, second only to GPT-6.2 Astra in Codex (0.78)\footref{fn:ale_leaderboard}, and on v1, GPT-5.5 and Claude Opus 4.7 score 0.46 and 0.41 in ALE-Claw against 0.45 and 0.36 in Codex and Claude Code.

\section{Method}
\label{sec:method}
We audit ALE by recording every run, finding signals of flaws in traces and code, counting each signal across all runs, and testing a repair for each flaw.
Our trace reading follows transcript-based audits~\cite{mohl2026autotranscript, kapoorHAL} and the signal-to-scanner steps of Dubois et al.~(\citeyear{2026duboisSevenSimpleSteps}), while code audits follow static audits of tasks, environments and graders~\cite{tu2026benchguard, wang2026aba}.
Following Raj et al.~\citeyear{2026rajModelHarnessInteract}, we trace failures back to the point where the run first goes wrong and assign it to the task, environment, agent, or grader.
Our repairs fall into 4 families: Agent and Environment Patches (P), a contract layer that keeps the tasks' output requirements in front of the agent (CL), a periodic0 self-check of requirements (B), or grader adjustments (G).
Additionally, we disclose where a grader or prompt flaw cannot be repaired under these rules, such as those requiring re-writing of the prompt or grader itself.

\subsection{Signals}
\label{subsec:signals}
We call any pattern a flaw leaves in a run record a signal that we can search for.
Following Dubois et al.~(\citeyear{2026duboisSevenSimpleSteps}), we turn what we see in a few exemplar traces into signals, build a scanner for each, and check the scanner against hand labels.
Our records answer different questions: the model requests show what the model was given on each call, the transcript shows what the agent thought and the actions it took, file timestamps and container state show what happened after the agent stopped, and the grader output shows what was scored.
Most of our signals compare two of these records, such as the task prompt against a later request, or an output's timestamp against the time the agent stopped.
We report a flaw only when a transcript, log or line of code shows it.

\subsubsection{Finding Signals in Failed Runs}
\label{subsubsec:finding_signals}
Runs that scored 0 and runs stopped at the wall-clock limit serve as a starting point since they give one of the clearest signs of failure, and reading these traces yield candidate signals.
For example, some agents state in their reasoning that they had lost the task, searched for instructions they could no longer find, or stopped naming required outputs soon after the harness compacted their context.
However, these phrases are relatively weak signals, since the wording differs in every run and they appear only when the agent notices the loss.
The model requests gave a stronger one: lines of the task prompt that appear in a run's first request but are missing from requests sent after compaction.
In the same way, an output file whose timestamp is later than the agent's stop time shows that work continued after the stop.

\subsubsection{Confirming Signals in Code}
\label{subsubsec:confirming_signals}
To find root causes, we took each strong signal and expanded our audit into the harness and run lifecycle code until we found the code path that produces it (Sec.~\ref{sec:results}).
That code path is a hidden flaw, present in every run whether or not the run triggers it and allowing us to search every run for its signal.

\subsubsection{Signals from Task and Grader Code}
\label{subsubsec:signal_from_task}
A grader flaw leaves no mark in the trace, since the grader runs after the agent stops and reports only a score.
We therefore tested each grader on outputs we wrote ourselves, so that we knew the right score in advance and any mismatch exposed the grader.
We classified grader errors in two directions, rejecting correct work or crediting work never done, and ran one sweep for each.
The fairness sweep gave each grader correct outputs that follow every public instruction, and when one failed, we flagged the grader line that failed it (G1,G3--G5).
The shortcut sweep gave each grader outputs made without the intended work, such as a placeholder file, and when one earned full score, we recorded the signal it would leave in a run, such as two outputs equal where they should differ (G2).

\subsection{Flaw Census}
\label{subsec:flaw_census}
For each confirmed signal, we express it as a template and search every run for its occurrence.
The form of each template follows the form of the associated signal: a phrase in a request or transcript becomes a regular expression, two outputs that should differ become a numeric comparison, and a write after time-stop becomes a timestamp check or container file diff.
With these templates, we counted network access and answer lookups, out-of-memory kills, writes after the agent stopped, upstream timeout deaths, and compaction losses.
The census reports how many runs showed the signal out of how many were searched and counts of affected tasks are listed in Fig.~\ref{fig:amend-map}.
After discovering over-counts in our compaction loss template, we read the hits by hand and reported verified counts as a lower bound.

\subsection{Repair and Test}
\label{subsubsec:repair_test}
Each finding leads to a proposed repair, which must leave the task unchanged.
For example, when compaction drops the task specification (A2), we re-attach the verbatim task prompt after each compaction.
We compare the performance of the patched and unpatched harnesses on the same tasks and seeds.
A score gain from a harness fix is credited only when the transcript shows the fix producing it.
A grader fix is accepted only if an offline regrade reproduces the recorded scores and a known wrong answer still fails.
Each post-fix score then receives one of four verdicts: (1) credited as a gain traced to the fix, (2) regrade, the same output scoring higher under the fixed grader, (3) variance, a gain with no fix acting, or (4) loss.
\section{Experiments}
\label{sec:experiments}
The flaws we discovered raise three questions about what an ALE score measures.
\textbf{RQ1:} \label{rq1} Where in the pipeline (task, environment, agent harness, grader) do flaws arise, and how many tasks does each one affect?
\textbf{RQ2:} \label{rq2} When a repair leaves the task unchanged, does the score change, and can the change be traced to the repair?
\textbf{RQ3:} \label{rq3} How much do harness repairs change each model's score, compared with the score change ALE attributes to swapping the harness?
This tests the ALE finding that the model accounts for more of the score than the harness does, drawing from GPT-5.5 runs in ALE-Claw that did not trigger hidden flaws such as reaching compaction thresholds.
\subsubsection{Models}
\label{subsubsec:experiments_models}
We chose seven models to vary the properties that decide how often a run meets a hidden flaw (Table~\ref{tab:models}).
Two frontier models, GPT-6.1 Terra and GPT-5.5, run through the OpenAI API with large context windows, and GPT-5.5 ties our runs to the leaderboard, which we check by also running it in the Codex harness on 16 tasks.
Five open-weight models run on vLLM on NVIDIA H200 and RTX PRO 6000 GPUs, where smaller context windows make compaction routine.
Among them, MiniMax M3.1 Flash, a 428B MoE, has a leaderboard score, so it anchors the open-weight models the way GPT-5.5 anchors the frontier ones.
Qwen3.8-27B-FP8 (Qwen3.8) and Devstral Small 2 (DS2) are dense models of similar size but Devstral lacks reasoning capability.
The Gemma 4 pair, 31B dense and 26B-A4B MoE, holds the model family fixed and varies only the architecture.
Every model runs at the thinking effort the harness requests, ``high'' for most models (Table~\ref{tab:models}).
\subsection{Tasks}
\label{subsubsec:experiments_tasks}
We evaluated 71 tasks from 86 Linux tasks of ALE v1.1, leaving out 7 whose grading requires a second LLM as the judge and 8 that run only in a nested virtual machine.
Each of these tasks runs in a Docker container on our own servers under a 2-hour limit that most task cards set with exception of six task cards that allow 4 to 8 hours.
\subsection{Configuration, Seeds, and Scoring}
\label{subsec:configs_and_seeds_scoring}
Each model runs in one of two configurations: ``unpatched'' and ``patched'' on the same tasks and seeds, with up to five seeds per task for Qwen3.8 and up to three for the other models.
The unpatched configuration runs ALE-Claw as released while the patched configuration adds every harness and environment repair in Sec.~\ref{sec:results} together.
On Qwen3.8, we additionally ran repairs one at a time as ablations, so that a gain can be traced to a single repair.
A task counts as ``solved'' when its score reaches the leaderboard threshold of $\geq$ 0.99.
Then, we compare and report mean scores on seeds where both configurations produce a valid score, \textit{e.g.}, the agent didn't look up answers, did not crash the container or copy placeholder values, etc.
Any invalid runs were marked contaminated and quarantined from comparison (Sec.~\ref{subsubsec:repair_test}).
\section{Amendments and Repairs}
\label{sec:results}

In this section, we discuss the flaws in each component that affected the most tasks, along with their repairs \textbf{RQ2}.
Fig.~\ref{fig:amend-map} answers \textbf{RQ1}, listing every flaw and the task where it was observed along with its repair, if appropriate.
\subsection{Task - S}
\label{subsec:task_s}
\subsubsection{Specification and Reference Conflict - S1}
The task specification is encoded in \texttt{main.py}, which serves it to the agent along with the task prompt and reference files, however, we found 3 tasks contained conflicts between the specification and the grader reference, causing the agent to receive incorrect prompt information.
For example, task 92 (CT geometry calibration) gives the agent a public \texttt{reconstruct.py} that hard-codes a full 360$^\circ$ scan, so an agent that calibrates correctly and renders with the supplied script still produces images that never match the reference, because the reference was rendered with a different scan-angle convention.
\textbf{Repair:} reconciles the grader by using the submitted geometry under the reference’s angle convention before comparing, allowing correct calibrations to pass, while miscalibrated geometry still scores 0.
\subsection{Environment - E}
\label{subsec:environment_e}
\subsubsection{Network Access Violations - E1, E3}
Several tasks specify that network access is not allowed, but this setting neither makes it into the prompt nor is enforced when the container is created.
Three task cards declare \texttt{vm.network.mode: ``off''}, but the harness never reads the field: \texttt{sandbox.py}'s \texttt{SandboxSpec} has no network field, and the container is started without a \texttt{--network} setting.

Within these containers, Qwen3.8, GPT-5.5, and GPT-6.1 Terra downloaded answers for two tasks from public mirrors instead of solving the task (E3).
On tasks without a written policy, which default to ``network on'' (E1), agents on 7 other tasks looked up answers: they found published reference outputs (\#139) or the task's own grader on the public ALE repo (\#54), used SEC's XBRL data in lieu of the supplied data (\#47), downloaded public ground truth, benchmark data or reference structures (\#113, \#117, \#135), or referenced a public dataset that answers an input-mapping question (\#8).
We marked all of these results as contaminated and excluded them from comparison.
All of Qwen3.8's look-ups came in unpatched runs and keeping them would have raised its pre-repair score on \#122, \#139 and \#54 to 1.0 (from 0.0, 0.0 and 0.6).
Keeping GPT-5.5 and GPT-6.1 Terra's contaminated runs would have moved either model's gain by less than 0.01.

Prior to our work, Epoch AI's audit~\cite{EcpohReviewALE} of 50 ALE tasks placed 9 of its 22 flagged tasks in a public-answer shortcut category.
We extend this search to all 71 in-scope Linux tasks and find 21, which agents exploited on 10 (E1, E3).
In their response~\cite{ALERespondEpoch}, the ALE authors point to a fix\footnote{\url{https://github.com/rdi-berkeley/agents-last-exam/pull/136}}, but it only blocks the network in local QEMU sandboxes, while the tasks we run are Docker only and remain open to network traffic.
\textbf{Repair} - We enforce the declared policy outside the container: egress is blocked for every user, root included, with no escape route (no Docker socket, no \texttt{NET\_ADMIN}, no inter-container traffic), while the model API stays reachable. Each task's own \texttt{uv.lock} is synced before the network is cut.
With the network off, agents could not download an answer, and on \#56 the agent scored 0.125 where every run with network access scored 0.
\subsubsection{Stopping Work on Time - E2}
\label{subsubsec:stopping_work}
Most tasks allow 2 hrs, and 6 in our subset allow up to 8 hrs, as set by \texttt{timeout\_s} in each \texttt{task\_card.json}.
At the time limit, the lifecycle orchestrator (\texttt{lifecycle.py}) stops the agent, but \textit{only} the agent: in 4 tasks, programs and experiments it had started keep running through output collection and grading, and in some cases, score higher such as task \#47: a background job the agent had launched kept writing graded files after the stop, raising the score from 0.039 to 0.046.
These runs were also excluded from comparison and even if we kept these runs, the trend in Fig.~\ref{fig:small_model_improve} would remain unchanged: smaller model gains more from looking up answers than the frontier models do, so excluding them lowers its score the most, which enlarges its gain.
\textbf{Repair} freezes all processes the agent started when the agent stops so the grader scores the state at the time limit.
\subsection{Agent - A}
\label{subsec:agent_a}
\subsubsection{Unwritten Outputs (A1)}
\label{subsubsec:self_checks}
Agent harnesses such as Codex and Claude Code keep a running plan that the agent updates as it works, but ALE-Claw has no plan tool and never tells the agent how much time is left, so runs often end with intermediate work in scratch files and the required outputs unwritten.
On 11 tasks, the agent reached the time limit with required outputs missing while the finished work was visible in the output traces.
\textbf{Repair} - We hypothesized that a simple, periodic output check of the required outputs inside the harness would get them written: every 15 minutes, the required outputs still missing are listed and agent is prompted to write them from its existing work, following an earlier approach used for LLM self-checking for harm moderation~\cite{phute2023llm}, except that the harness checks only whether each output exists.
After a check, the agent wrote the missing outputs on 6 tasks, raising each task’s score by 0.38 on average.
\subsubsection{Compaction Erases Task Specification (A2)}
Compaction context erasure problems affected 11 tasks, starting from a 200K-token context window the harness assumes when it cannot resolve the model’s own (131K for Qwen3.8-27B), so unpatched runs mostly compact only after the server rejects an over-long request.
Even once the summary call succeeds, compaction still wipes the task specification and the agent’s notes: summaries are capped at 2,048 tokens and retain the required outputs in under 3\% of summaries, and post-compaction re-sends only \texttt{AGENTS.md}, so the task prompt is no longer in context.
\subsubsection{Infinite Compaction Overflow Loop (A3)}
\label{subsubsec:infinite_compaction}
Compaction also caused overflow loops even when the context size is manually set by the user, because it keeps the last 3 turns whole regardless of size and measures the remainder at about 4 characters per token, which undercounts dense numeric output, so the compacted request stays over the window and each retry resends it until the time limit.
ALE’s own harness analysis missed this because it used GPT-5.5 against a 1M-token window, where compaction never triggered.
The 200K default is undocumented, so a smaller-window model can run correctly only if the operator finds and sets the window themselves, and even then the overflow loop can occur.
\textbf{Repair} - For both, we ask the vLLM server for the model’s context window and set the window to match, re-attach the verbatim task prompt after every compaction, and, after a length rejection, shorten the largest kept outputs until the request fits.

\subsection{Grader - G}
\label{subsec:grader}
Here we discuss instances where grader code often applies procedures, thresholds and calculations that the task does not disclose.
Note that in some cases (G1,G2), we do not test repairs since they possibly involve re-writing the task or prompt and re-testing, which is beyond the scope of this work (Sec.~\ref{subsubsec:repair_test}).
\subsubsection{Undisclosed Procedure or Interface (G1)}
\label{subsubsec:undisclosed_procedure}
In 10 tasks, graders apply a step the task never states.
\textit{e.g.}, In task \#132, the grader pairs each observation with model output at a fixed depth offset before computing RMSE, a binning rule the task never states; the text says only ``RMSE below $1.5^\circ$ C''.
An agent reporting a continuous profile without binning can miss the threshold.

\begin{figure}[t]
  \centering
  \includegraphics[width=\columnwidth]{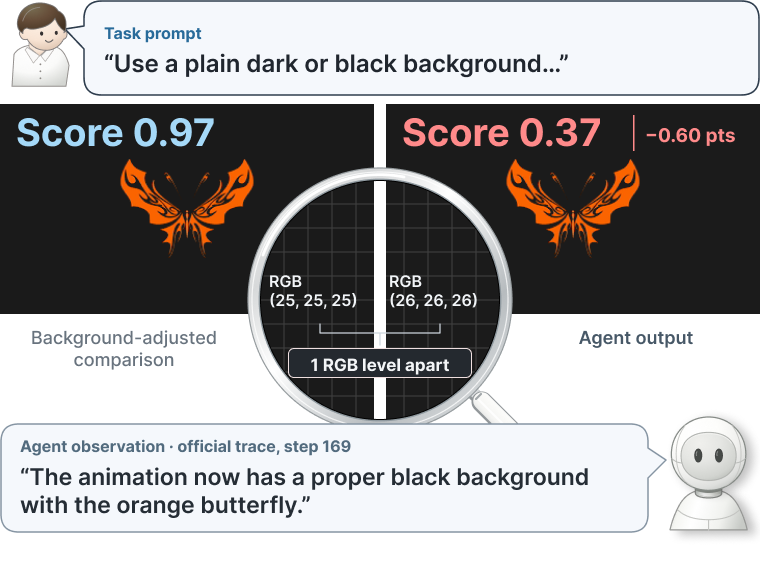}
  \caption{\protect\small Equivalent answers rejected (G3) that even humans might not distinguish. The task prompt asks for ``a plain dark or black background'' without further specificity. The scorer, however, counts any pixel brighter than RGB (25, 25, 25) as part of the butterfly. A one-level background change reduces the score from 0.97 to 0.37. Render from~\cite{ALERespondEpoch}.}
  \label{fig:butterfly-dark}
\end{figure}
\subsubsection{Placeholder Work Earns Credit (G2)}
\label{subsubsec:placeholder_work}
Grader audits on 9 tasks showed that placeholder or invented output can earn partial or full credit.
In task \#131, the reported $\tau$-leap results were identical to the exact-simulation results, because the agent’s code copied one into the other instead of running $\tau$-leaping passing a gate, and scoring 0.89.
On \#142, the reported regression estimates were identical to the paper’s published estimates, because the agent entered them in from the paper’s table instead of running the regression scoring a perfect 1.0.
All of these instances were flagged and excluded from every score comparison.
Both flagged runs are GPT-5.5's (\#131 at 0.89 and \#142 at 1.0). Keeping them would have changed GPT-5.5's patched mean by less than 0.01 and leave Qwen3.8's unchanged.
\subsubsection{Narrow Equivalence (G3)}
\label{subsubsec:narrow_equivalence}
On 7 tasks the grader rejects an answer that is equivalent to the reference.
The butterfly animation task\footnote{example comes from auditing public scorer on a Windows task outside Linux subset} is a clear case:
The task prompt asks for ``a plain dark or black background'' without giving a specific threshold, however the grader treats every pixel whose grayscale value exceeds 25 (of 255) as butterfly (Fig.~\ref{fig:butterfly-dark}).
Therefore, a background of \texttt{rgb(25,25,25)} passes while even an imperceptible increase to \texttt{rgb(26,26,26)} is counted as foreground across the whole frame (Fig.~\ref{fig:butterfly-dark}).
This interprets a silhouette that spans the frame, so it doesn't measure wing flap or flight path, cause the required motion components to fall below 0.65, resulting in a score cap of 0.55, even when the butterfly is seen to be animated upon visual inspection.
Without a stated threshold, following the prompt does not guarantee a pass: even an expert animator who picked a near-black gray would fail on the unstated threshold.

\section{Discussion}
Repairs narrow the gap between frontier and open-weight models: Qwen3.8 now solves two tasks only GPT-5.5 solved before and four that GPT-5.5 could not solve, and the open-weight models gain most overall (\textbf{RQ3}, Fig.~\ref{fig:small_model_improve}), so part of the published gap comes from flaws that only smaller models trigger.
This raises the question of what ALE evaluates: an agent's capability at the task, or its ability to get past obstacles the task does not state.
These repairs move scores by up to 8.7 points, more than the 1 to 5 point gaps ALE reports between harnesses on v1 (Sec.~\ref{subsubsec:ale-claw}).
This raises the question of what ALE evaluates: an agent's capability at the task, or its ability to get past obstacles the task does not state.
If the latter is intended, the task should say so, and otherwise we recommend the following best practices for benchmark evaluation:
\begin{enumerate}
  \item Benchmark evaluation should evaluate traces that include output files and grader reports, since every signal we used compares these records (Sec.~\ref{subsec:signals}).
  \item Enforce declared policy and verify the enforcement, since an agent uses whatever tools the environment leaves open (Sec.~\ref{sec:results}).
  \item Log harness interventions such as compaction, timeouts and stops as events in the trace, so that their effects can be read directly (Sec.~\ref{subsubsec:self_checks}).
  \item Disclose appropriate grading procedure and threshold in the task specification and ask whether a domain expert could pass using only the public instructions (Sec.~\ref{subsubsec:undisclosed_procedure}).
\end{enumerate}
\subsubsection{Limitations}
Our seven models span size, architecture and access, but only Qwen3.8 has five seeds and ablations, the others have three.
Because discovery ran through Qwen3.8's failures, the defects we found are the ones an open-weight model with a small context window triggers.
Our runs are also spread over three servers with two GPU types and our grader repairs reflect our own judgment of which answers are equivalent, which domain experts could confirm.
\section{Conclusion}
We presented the \textbf{\tool{}}, repairs to hidden flaws in the ALE benchmark pipeline that skew results and undermine trust.
Our repairs cover all components within the pipeline, from the agent harness and environment to the grader.
The repairs help smaller open-weight models the most, narrowing the gap to frontier models, as part of the gap between them comes from the pipeline itself.
We hope future benchmark designs incorporate our recommendations to help build more trustworthy and accurate benchmarks that better measure model capabilities.
\section{Generative AI Usage Statement}
\label{sec:gen_ai_disclosure}
ChatGPT was used to assist in generating the illustrative concepts in Figure 1 and 3, and the initial chart structure of Figure 2.
All generated visual was reviewed and verified by the authors to ensure technical accuracy.

\bibliography{references}

\begin{thebibliography}{25}
\providecommand{\natexlab}[1]{#1}

\bibitem[{ALE(2026)}]{ALERespondEpoch}
ALE. 2026.
\newblock Public {Response}: {Verifier} {Check} from {Epoch} {AI} — {Agents}'
  {Last} {Exam}.

\bibitem[{Anthropic(2026)}]{2026InfrastructureNoiseAgentic}
Anthropic. 2026.
\newblock Infrastructure noise in agentic coding evals.

\bibitem[{Bean et~al.(2025)Bean, Kearns, Romanou, Hafner, Mayne, Batzner,
  Foroutan~Eghlidi, Schmitz, Korgul, Batra, Deb, Beharry, Emde, Foster, Gausen,
  Grandury, Han, Hofmann, Ibrahim, Kim, Kirk, Lin, Liu, Luettgau, Magomere,
  Rystrøm, Sotnikova, Yang, Zhao, Bibi, Bosselut, Clark, Cohan, Foerster, Gal,
  Hale, Raji, Summerfield, Torr, Ududec, Rocher, and Mahdi}]{2025beanmeasure}
Bean, A.~M.; Kearns, R.~O.; Romanou, A.; Hafner, F.~S.; Mayne, H.; Batzner, J.;
  Foroutan~Eghlidi, N.; Schmitz, C.; Korgul, K.; Batra, H.; Deb, O.; Beharry,
  E.; Emde, C.; Foster, T.; Gausen, A.; Grandury, M.; Han, S.; Hofmann, V.;
  Ibrahim, L.; Kim, H.; Kirk, H.~R.; Lin, F.; Liu, G.; Luettgau, L.; Magomere,
  J.; Rystrøm, J.; Sotnikova, A.; Yang, Y.; Zhao, Y.; Bibi, A.; Bosselut, A.;
  Clark, R.; Cohan, A.; Foerster, J.; Gal, Y.; Hale, S.; Raji, D.; Summerfield,
  C.; Torr, P.; Ududec, C.; Rocher, L.; and Mahdi, A. 2025.
\newblock Measuring what matters: {Construct} validity in large language model
  benchmarks.
\newblock In Belgrave, D.; Zhang, C.; Lin, H.; Pascanu, R.; Koniusz, P.;
  Ghassemi, M.; and Chen, N., eds., \emph{Advances in neural information
  processing systems}, volume 38, Main Conference. Curran Associates, Inc.

\bibitem[{DeepMind(2026)}]{Gemini4Argon}
DeepMind, G. 2026.
\newblock Gemini 4 {Argon} - {Model} {Card}.

\bibitem[{Dong et~al.(2026)Dong, Ma, Wang, Li, Liu, Deng, Zhan, and
  Qian}]{2026dongHowBenchmarksMisScore}
Dong, Z.; Ma, Z.; Wang, Z.; Li, Y.; Liu, Z.; Deng, R.; Zhan, Q.; and Qian, R.
  2026.
\newblock How {Benchmarks} {Mis}-{Score} {Computer}-{Use} {Agents}.
\newblock ArXiv:2607.28367 [cs.AI].

\bibitem[{Dubois et~al.(2026)Dubois, Zorer, Hamin, Skinner, Souly, Wynne,
  Coppock, Satos, Kapoor, Dev, Juchems, Mai, Flesch, Luettgau, Teague, Patey,
  Allaire, Pacchiardi, Hernandez-Orallo, and
  Ududec}]{2026duboisSevenSimpleSteps}
Dubois, M.; Zorer, E.; Hamin, M.; Skinner, J.; Souly, A.; Wynne, J.; Coppock,
  H.; Satos, L.; Kapoor, S.; Dev, S.; Juchems, K.; Mai, K.; Flesch, T.;
  Luettgau, L.; Teague, C.; Patey, E.; Allaire, J.~J.; Pacchiardi, L.;
  Hernandez-Orallo, J.; and Ududec, C. 2026.
\newblock Seven simple steps for log analysis in {AI} systems.
\newblock ArXiv:2604.09563 [cs.AI] version: 1.

\bibitem[{EpochAI(2026)}]{EcpohReviewALE}
EpochAI. 2026.
\newblock Agents’ {Last} {Exam} v1.1 – {Benchmark} review.

\bibitem[{Gema et~al.(2025)Gema, Leang, Hong, Devoto, Mancino, Saxena, He,
  Zhao, Du, Ghasemi~Madani, Barale, McHardy, Harris, Kaddour, Van~Krieken, and
  Minervini}]{gema2025mmlu}
Gema, A.~P.; Leang, J. O.~J.; Hong, G.; Devoto, A.; Mancino, A. C.~M.; Saxena,
  R.; He, X.; Zhao, Y.; Du, X.; Ghasemi~Madani, M.~R.; Barale, C.; McHardy, R.;
  Harris, J.; Kaddour, J.; Van~Krieken, E.; and Minervini, P. 2025.
\newblock Are {We} {Done} with {MMLU}?
\newblock In Chiruzzo, L.; Ritter, A.; and Wang, L., eds., \emph{Proceedings of
  the 2025 {Conference} of the {Nations} of the {Americas} {Chapter} of the
  {Association} for {Computational} {Linguistics}: {Human} {Language}
  {Technologies} ({Volume} 1: {Long} {Papers})}, 5069--5096. Albuquerque, New
  Mexico: Association for Computational Linguistics.
\newblock ISBN 979-8-89176-189-6.

\bibitem[{Hasan and Lwowski(2026)}]{hasan2026same}
Hasan, A.~J.; and Lwowski, J. 2026.
\newblock Same {Outputs}, {Different} {Scores}: {Auditing} the {Unchecked}
  {Graders} of {Multimodal} {LLM} {Benchmarks}.
\newblock ArXiv:2611.03377 [cs.AI].

\bibitem[{Kapoor et~al.(2026)Kapoor, Stroebl, Kirgis, Nadgir, Siegel, Wei, Xue,
  Chen, Chen, Utpala, Ndzomga, Oruganty, Luskin, Liu, Yu, Arora, Hahm, Trivedi,
  Sun, Lee, Jin, Mai, Zhou, Zhu, Bommasani, Kang, Song, Henderson, Su, Liang,
  and Narayanan}]{kapoorHAL}
Kapoor, S.; Stroebl, B.; Kirgis, P.; Nadgir, N.; Siegel, Z.; Wei, B.; Xue, T.;
  Chen, Z.; Chen, F.; Utpala, S.; Ndzomga, F.; Oruganty, D.; Luskin, S.; Liu,
  K.; Yu, B.; Arora, A.; Hahm, D.; Trivedi, H.; Sun, H.; Lee, J.; Jin, T.; Mai,
  Y.; Zhou, Y.; Zhu, Y.; Bommasani, R.; Kang, D.; Song, D.; Henderson, P.; Su,
  Y.; Liang, P.; and Narayanan, A. 2026.
\newblock Holistic agent leaderboard: {The} missing infrastructure for {AI}
  agent evaluation.
\newblock In Vondrick, C.; Hariharan, B.; Raffel, C.; Pinto, L.; Yang, D.; and
  Faust, A., eds., \emph{International conference on learning representations},
  volume 2026, 98778--98849.

\bibitem[{Kapoor et~al.(2025)Kapoor, Stroebl, Siegel, Nadgir, and
  Narayanan}]{kapoor2025agentmatter}
Kapoor, S.; Stroebl, B.; Siegel, Z.~S.; Nadgir, N.; and Narayanan, A. 2025.
\newblock {AI} agents that matter.
\newblock \emph{Transactions on Machine Learning Research}.

\bibitem[{Ludwig et~al.(2026)Ludwig, Ahmad, Majumdar, and
  Ginsburg}]{2026ludwigShortcuttingFix}
Ludwig, N.; Ahmad, W.~U.; Majumdar, S.; and Ginsburg, B. 2026.
\newblock Shortcutting the {Fix}: {Identifying} and {Categorizing} {Agentic}
  {Exploits} in {Software} {Engineering} {Benchmarks}.
\newblock ArXiv:2609.06780 [cs.SE].

\bibitem[{Mohl et~al.(2026)Mohl, Gardner-Challis, Dubois, Coppock,
  Allan-Rahill, Yim, Sójka, Mann, and Olive}]{mohl2026autotranscript}
Mohl, J.; Gardner-Challis, N.; Dubois, M.; Coppock, H.; Allan-Rahill, B.; Yim,
  K.; Sójka, D.; Mann, J.; and Olive, J. 2026.
\newblock Automated {Transcript} {Analysis} for {Detecting} {Flaws} in
  {Agentic} {Benchmarks}.
\newblock ArXiv:2607.27518 [cs.AI].

\bibitem[{Nadgir et~al.(2026)Nadgir, Kapoor, Liu, Kirgis, Orona, Rabanser,
  Bayer, Shetty, Ling, Chan-Sew, Nakagawa, Utpala, Siegel, and
  Narayanan}]{nadgir2026life}
Nadgir, N.; Kapoor, S.; Liu, K.; Kirgis, P.; Orona, M.; Rabanser, S.; Bayer,
  T.; Shetty, A.; Ling, Y.; Chan-Sew, D.; Nakagawa, R.; Utpala, S.; Siegel,
  Z.~S.; and Narayanan, A. 2026.
\newblock Life after benchmark saturation: a case study of {CORE}-bench.
\newblock In \emph{Second workshop on agents in the wild: {Safety}, security,
  and beyond}.

\bibitem[{OpenAI(2026)}]{GPT6AstraNew}
OpenAI. 2026.
\newblock {GPT}-6 {Astra}: {A} new generation of intelligence.

\bibitem[{OpenClaw-Foundation(2026)}]{OpenClawHarness}
OpenClaw-Foundation, O. 2026.
\newblock {OpenClaw} — {Open}-{Source} {AI} {Assistant}.

\bibitem[{Phute et~al.(2024)Phute, Helbling, Hull, Peng, Szyller, Cornelius,
  and Chau}]{phute2023llm}
Phute, M.; Helbling, A.; Hull, M.~D.; Peng, S.; Szyller, S.; Cornelius, C.; and
  Chau, D.~H. 2024.
\newblock {LLM} {Self} {Defense}: {By} self examination, {LLMs} know they are
  being tricked.
\newblock In \emph{The second tiny papers track at {ICLR} 2024}.

\bibitem[{Raj et~al.(2026)Raj, Gupta, Mahmoud, Dumitru, Yi, Sabharwal, and
  He}]{2026rajModelHarnessInteract}
Raj, H.; Gupta, V.; Mahmoud, A.; Dumitru, R.-G.; Yi, D.; Sabharwal, A.; and He,
  Y. 2026.
\newblock Model or {Harness}? {An} {Interaction}-{Centric} {Taxonomy} for
  {Localizing} {Agent} {Failures}.
\newblock ArXiv:2607.28802 [cs.AI].

\bibitem[{Shao et~al.(2026)Shao, Chen, Zhang, Pan, and
  Luo}]{shao2026hackdetect}
Shao, J.; Chen, H.; Zhang, W.; Pan, M.; and Luo, B. 2026.
\newblock Do {Agent} {Benchmarks} {Measure} {Capability}? {Protocol} {Validity}
  in the {Age} of {Agentic} {AI}.
\newblock ArXiv:2607.22368 [cs.AI].

\bibitem[{Sun et~al.(2026)Sun, Han, Zhang, Pang, Wang, Cat, Huang, and
  {Others}}]{2026sunAgentsLastExam}
Sun, Y.; Han, X.; Zhang, W.; Pang, Y.; Wang, T.; Cat, Y.; Huang, Y.; and
  {Others}. 2026.
\newblock Agents' {Last} {Exam}.
\newblock ArXiv: 2606.05405 Series: 1 tex.pubstate: prepublished.

\bibitem[{Tu et~al.(2026)Tu, Wang, Lu, Huang, Qu, and
  Mostafavi}]{tu2026benchguard}
Tu, X.; Wang, T.; Lu, Y.; Huang, K.; Qu, Y.; and Mostafavi, S. 2026.
\newblock Who {Guards} the {Benchmarks}? {Automated} {Auditing} of {LLM}
  {Agent} {Benchmarks}.
\newblock ArXiv:2604.24955 [cs.CL].

\bibitem[{Wang et~al.(2026{\natexlab{a}})Wang, Li, Mang, Cheung, Sen, and
  Song}]{wang2026benchjack}
Wang, H.; Li, H.; Mang, Q.; Cheung, A.; Sen, K.; and Song, D.
  2026{\natexlab{a}}.
\newblock Do {Androids} {Dream} of {Breaking} the {Game}? {Systematically}
  {Auditing} {AI} {Agent} {Benchmarks} with {BenchJack}.
\newblock ArXiv:2605.12673 [cs.AI].

\bibitem[{Wang et~al.(2026{\natexlab{b}})Wang, Bianchi, Zhu, Nie, Kwon,
  Dhingra, and Zou}]{wang2026aba}
Wang, J.; Bianchi, F.; Zhu, S.; Nie, F.; Kwon, Y.; Dhingra, B.; and Zou, J.
  2026{\natexlab{b}}.
\newblock Automated {Benchmark} {Auditing} for {AI} {Agents} and {Large}
  {Language} {Models}.
\newblock ArXiv:2605.26079 [cs.CL].

\bibitem[{Xue et~al.(2026)Xue, Aleithan, Enan, Uddin, and
  Wang}]{2026xueswebenchplus}
Xue, H.; Aleithan, R.; Enan, N.; Uddin, G.; and Wang, S. 2026.
\newblock {SWE}-{Bench}+: {Enhanced} {LLM} {Coding} {Benchmark}.
\newblock In \emph{Proceedings of the 3rd {ACM} {International} {Conference} on
  {AI}-{Powered} {Software}}, {AIware} '26, 332--339. New York, NY, USA:
  Association for Computing Machinery.
\newblock ISBN 979-8-4007-2601-9.

\bibitem[{Zhu et~al.(2026)Zhu, Jin, Pruksachatkun, Zhang, Liu, Cui, Kapoor,
  Longpre, Meng, Weiss, and {others}}]{2026zhuestablishing}
Zhu, Y.; Jin, T.; Pruksachatkun, Y.; Zhang, A.; Liu, S.; Cui, S.; Kapoor, S.;
  Longpre, S.; Meng, K.; Weiss, R.; and {others}. 2026.
\newblock Establishing best practices in building rigorous agentic benchmarks.
\newblock \emph{Advances in Neural Information Processing Systems}, 38.

\end{thebibliography}
\section{Appendix}
\label{sec:appendix}

\noindent
\begin{minipage}{\columnwidth}
  \centering
  \includegraphics[width=\columnwidth]{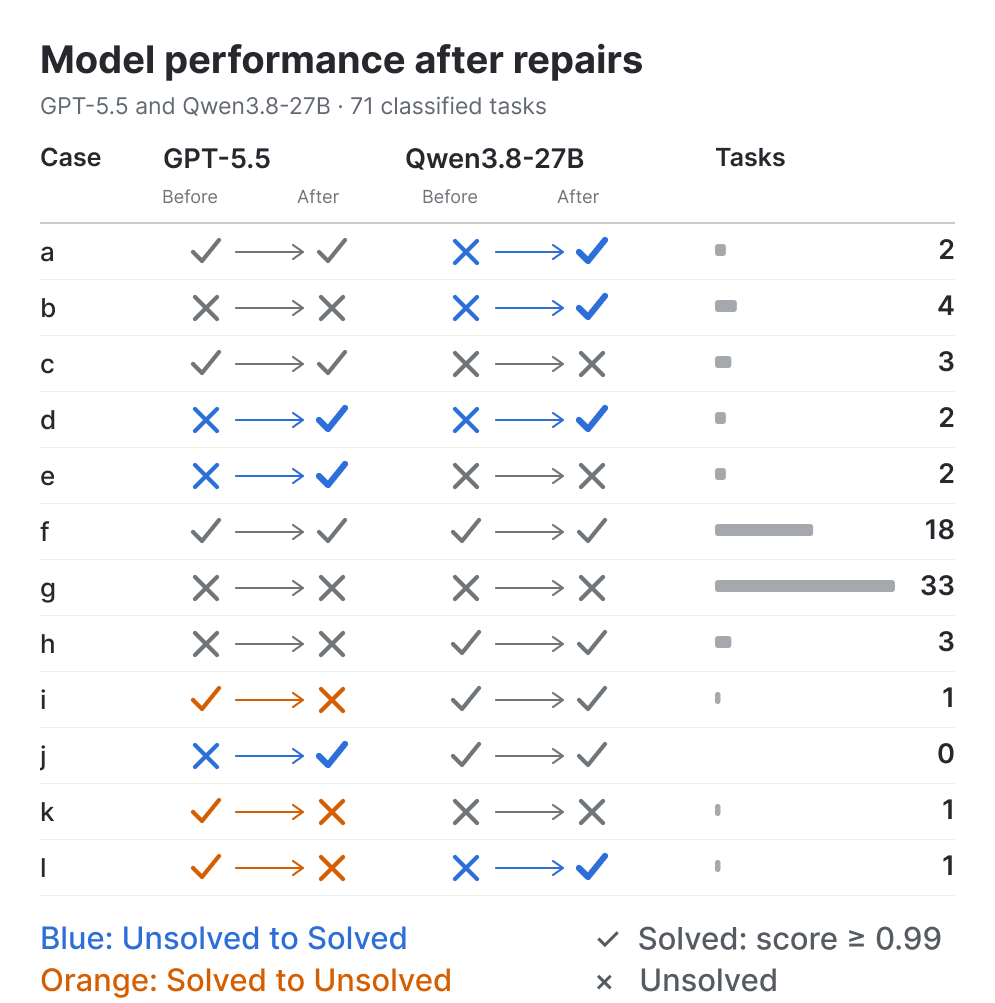}
  \captionof{figure}{Baseline-to-patched outcomes for the Frontier and Small model
    across eleven cases. Frontier baselines use GPT-5.5's own unpatched run
    where one exists, and otherwise the best official trace per task.
    Frontier patched outcomes use GPT-5.5 with our fixes and one seed, with the baseline outcome carried forward where no patched run exists.
  Small model outcomes use the best Qwen3.8-27B run for each condition.}
  \label{fig:case-transitions}
\end{minipage}

\noindent
\begin{minipage}{\columnwidth}
  \centering
  \scriptsize
  \setlength{\tabcolsep}{2pt}
  \begin{tabular}{@{}lllrrrrr@{}}
    \toprule
    \textbf{Model} & \textbf{Context} & \textbf{Effort} & \textbf{Tasks} & \textbf{Seeds} & \textbf{U} & \textbf{P} & \textbf{Runs} \\
    \midrule
    GPT-6.1 Terra & 262K & high & 71 & 3 & 213 & 213 & 426 \\
    GPT-5.5 & 262K & high & 71 & 3 & 213 & 213 & 426 \\
    Qwen3.8 & 131K & high & 71 & 5 & 355 & 355 & 710 \\
    DS2 & 131K & N/A$^{\ast}$ & 71 & 3 & 213 & 213 & 426 \\
    MiniMax M3.1 & 128K & high & 71 & 3 & 213 & 213 & 426 \\
    Gemma 4 31B & 65K & high & 71 & 3 & 213 & 213 & 426 \\
    Gemma 4 26B-A4B & 65K & high & 71 & 3 & 213 & 213 & 426 \\
    \bottomrule
  \end{tabular}\par
  \captionof{table}{Models, settings, and runs. The GPT models run through the OpenAI API and the others on vLLM. U is unpatched, P is patched. $^{\ast}$DS2 does not reason.}
  \label{tab:models}
\end{minipage}

\end{document}